\documentclass[letterpaper]{article} % DO NOT CHANGE THIS
\usepackage{aaai2027}  % DO NOT CHANGE THIS
\usepackage[hyphens]{url}  % DO NOT CHANGE THIS
\usepackage{graphicx} % DO NOT CHANGE THIS
\usepackage{natbib}  % DO NOT CHANGE THIS AND DO NOT ADD ANY OPTIONS TO IT
\usepackage{caption} % DO NOT CHANGE THIS AND DO NOT ADD ANY OPTIONS TO IT
\DeclareCaptionStyle{ruled}{labelfont=normalfont,labelsep=colon,strut=off} % DO NOT CHANGE THIS

\usepackage{booktabs}
\usepackage{amsmath}
\usepackage{amssymb}
\usepackage{multirow}

\title{DTD-Amodal: Structure-and-Detail Dual-Teacher Distillation for Fast and High-Quality Amodal Completion}
\author{
    Chengjie Yi, Xinyang Li, Zhangyu Lai, Shengchuan Zhang\corresponding
}
\affiliations{
    Key Laboratory of Multimedia Trusted Perception and Efficient Computing, \\
    Ministry of Education of China, Xiamen University, China \\
    yichengjie@stu.xmu.edu.cn, zsc\_2016@xmu.edu.cn
}

\begin{document}

\maketitle

\begin{figure*}[!t]
    \centering
    \includegraphics[width=0.95\textwidth]{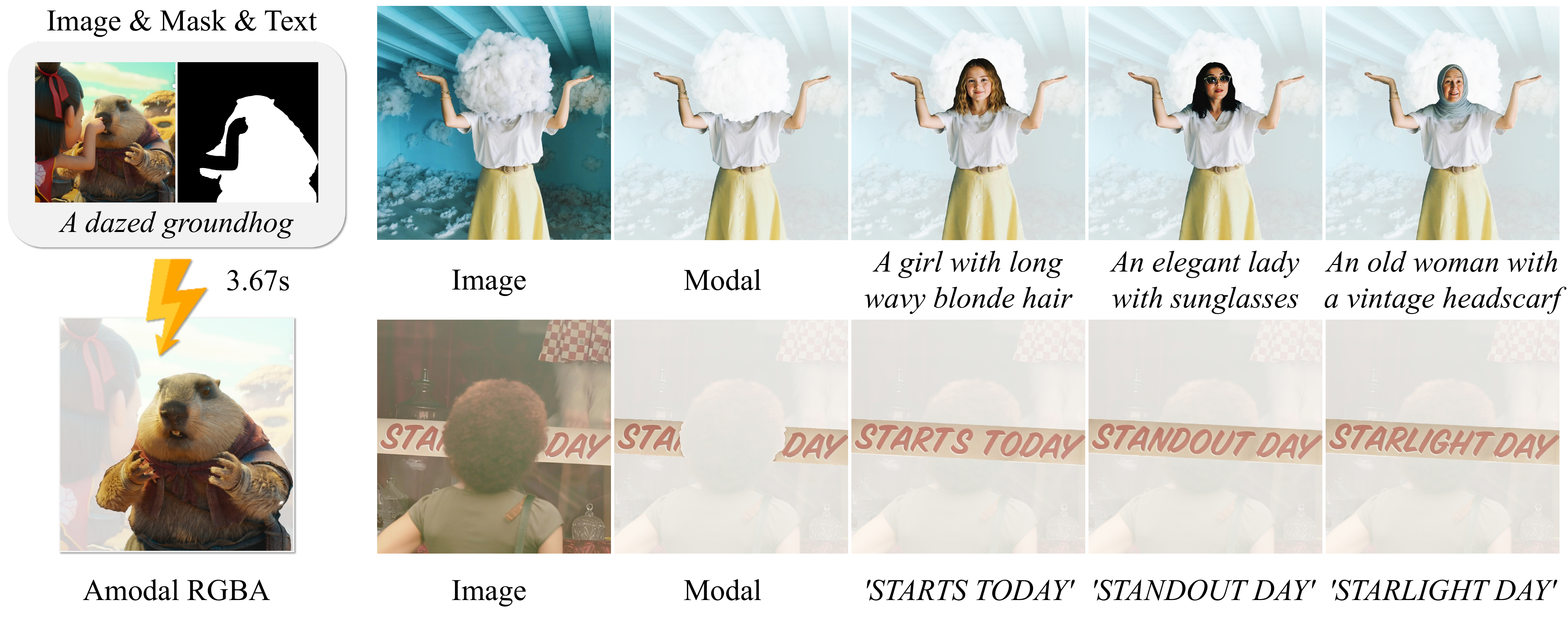}
    \caption{DTD-Amodal enables fast, high-quality and text-guided amodal completion.}
  \label{fig:teaser}
\end{figure*}

\begin{abstract}
    Amodal completion aims to reconstruct plausible content for occluded regions. Although diffusion models exhibit strong generative ability, their application to amodal completion is limited by scarce ground-truth occlusion data and expensive iterative sampling.
    We propose DTD-Amodal, a novel Structure-and-Detail Dual-Teacher Distillation framework for fast and high-quality amodal completion. A structure-aware teacher provides structural completion guidance, while a detail-rich generative teacher enhances visual realism. Notably, the student distillation stage requires no paired amodal annotations and can leverage large-scale unlabeled web images.
    To coordinate the two teachers, we introduce Noise-Adaptive Teacher Routing, which routes supervision according to the diffusion noise level: the Structure Teacher guides high-noise stages for structural reasoning, while the Detail Teacher refines low-noise stages for texture fidelity. This design enables efficient 4-step inference while preserving structural consistency and photorealism.
    Extensive experiments show that our method improves structural accuracy and visual quality over strong baselines, generalizes qualitatively to unseen scenes, and supports flexible text-guided control.
\end{abstract}

\begin{links}
    \link{Code}{https://github.com/YiFall/DTD-Amodal}
\end{links}

\section{Introduction}
\label{sec:intro}

Image deocclusion, or amodal completion, reconstructs visually coherent content for partially occluded image regions. It is a core capability for 3D scene understanding with partial observations, with applications ranging from 2D content generation~\cite{yin2026qwen} to 3D scene reconstruction~\cite{yao2502cast}. Driven by advances in diffusion-based generative models, recent approaches~\cite{ozguroglu2024pix2gestalt, ao2025open, li2025synergyamodal, fan2025multi} have significantly improved the visual realism and structural accuracy of completed images. However, despite these advances, achieving fast and high-fidelity deocclusion in diverse real-world scenes remains challenging.

Two fundamental challenges limit existing methods. First, there is a severe lack of large-scale, high-quality datasets containing paired occluded images and their ground-truth completions. Real-world occlusions are complex and semantically entangled, making reliable annotation prohibitively expensive. Consequently, most methods rely on small curated or synthetic datasets, limiting generalization and often leading to artifacts such as texture inconsistency or content hallucination. Second, even with modern acceleration techniques, full diffusion sampling remains computationally costly, hindering broader application in interactive or real-time scenarios.

\begin{figure}[!t]
    \centering
    \includegraphics[width=1\columnwidth]{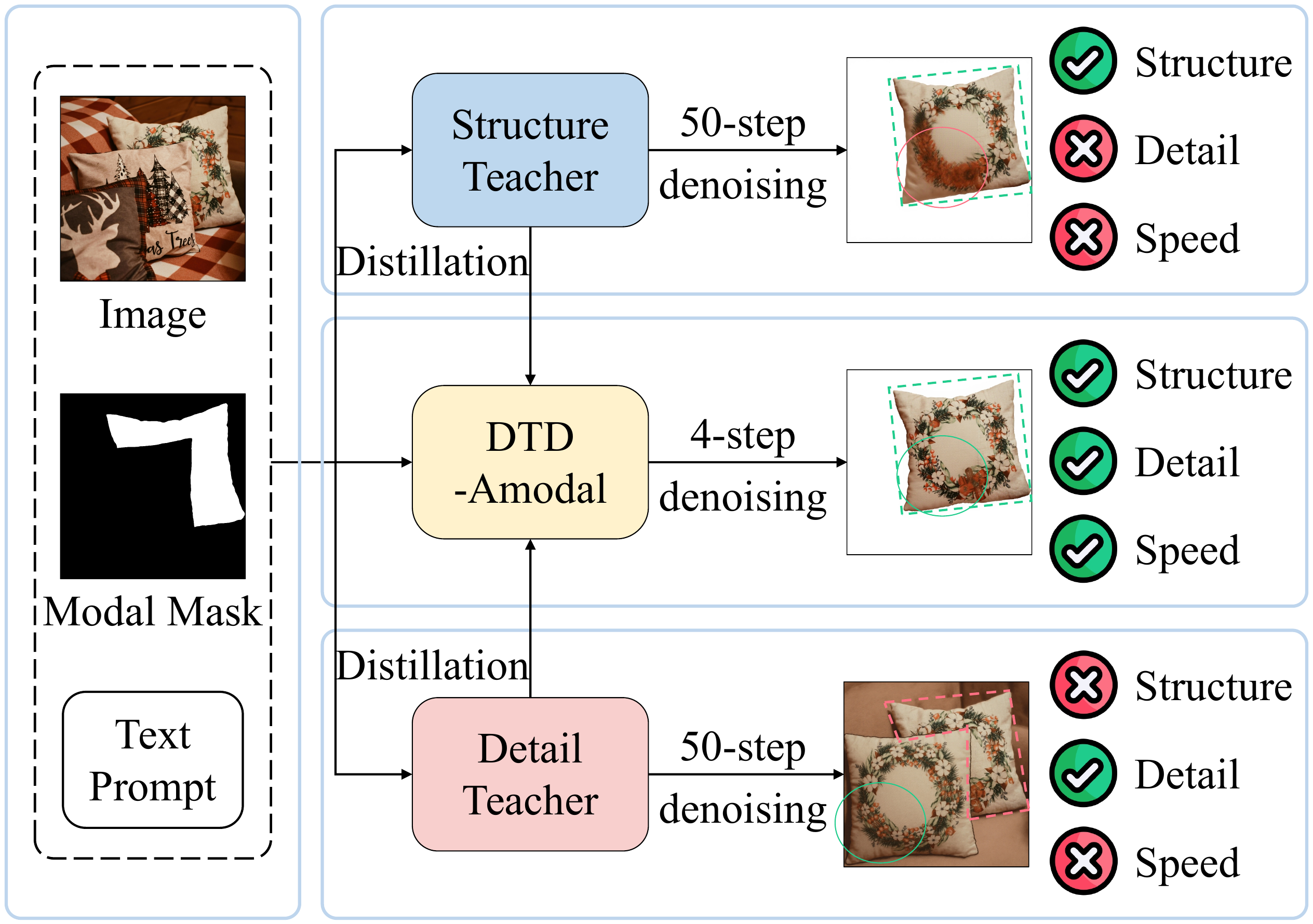}
    \caption{Motivation of Dual-Teacher Distillation. The Detail Teacher is the original FLUX.1-Fill, while the Structure Teacher is its amodal fine-tuned counterpart.}
  \label{fig:motivation}
\end{figure}

As illustrated in Fig.~\ref{fig:motivation}, state-of-the-art generative models such as FLUX.1-Fill~\cite{flux2024} excel at photorealistic inpainting but inherently lack amodal awareness—they cannot hallucinate plausible content for occluded regions. Fine-tuning such models on amodal datasets (e.g., SynergyAmodal16K~\cite{li2025synergyamodal}) endows them with structural completion ability, but inevitably degrades their generative fidelity due to the limited scale and diversity of available amodal annotations. This creates an inherent trade-off: a single model struggles to achieve both structural completion capability and high-fidelity visual generation simultaneously. 

To break this trade-off, we propose DTD-Amodal, a Structure-and-Detail Dual-Teacher Distillation framework. Rather than forcing a single model to handle both tasks, we leverage two complementary teachers: the Structure Teacher, obtained by fine-tuning FLUX.1-Fill on amodal data, provides structural completion guidance; and the Detail Teacher, the original FLUX.1-Fill model itself, supplies photorealistic texture supervision. The student distillation stage itself requires no paired amodal annotations and can be trained on large-scale unlabeled web images with automatically derived auxiliary signals. To effectively integrate the two teachers, we draw inspiration from prior work~\cite{balaji2022ediff, reuss2025efficient} that demonstrated the distinct roles of different noise levels in diffusion models—high-noise stages primarily govern global structure while low-noise stages refine fine-grained details. Building on this insight, we introduce Noise-Adaptive Teacher Routing (NATR), which assigns teacher supervision according to the noise level: the Structure Teacher guides high-noise stages for structural reasoning, while the Detail Teacher supervises low-noise stages for texture fidelity. This design enables efficient 4-step inference while preserving both structural consistency and photorealism.

Extensive experiments across multiple benchmarks demonstrate that our method improves structural accuracy and visual quality over strong baselines, while requiring only 4 inference steps at $1024\times 1024$ resolution—$\mathbf{12.5\times}$ fewer denoising steps than a standard 50-step pipeline. Furthermore, as illustrated in Fig.~\ref{fig:teaser}, our model supports flexible text-guided control for fine-grained semantic manipulation of completed regions, transforming passive completion into an interactive generation process.

Our contributions are summarized as follows:

$\bullet$ 
We introduce Structure-and-Detail Dual-Teacher Distillation, a novel framework that resolves the tension between structural completion ability and generative fidelity by synergistically distilling two complementary teacher models. The student distillation stage requires no paired amodal annotations and can be trained on large-scale unlabeled web images.

$\bullet$ 
We propose Noise-Adaptive Teacher Routing, a strategy that routes teacher supervision according to diffusion noise levels, allowing the student to learn object structures from the Structure Teacher at high-noise stages and refine visual details from the Detail Teacher at low-noise stages.

$\bullet$ 
Extensive experiments on COCOA, BSDSA, and the benchmark of Ao et al. show consistent gains in structural accuracy and visual quality, with photorealistic results in just 4 inference steps. The model further supports flexible text-guided control for fine-grained semantic manipulation of completed regions.

\section{Related Works}

\begin{figure*}[!t]
    \centering
    \includegraphics[width=0.95\linewidth]{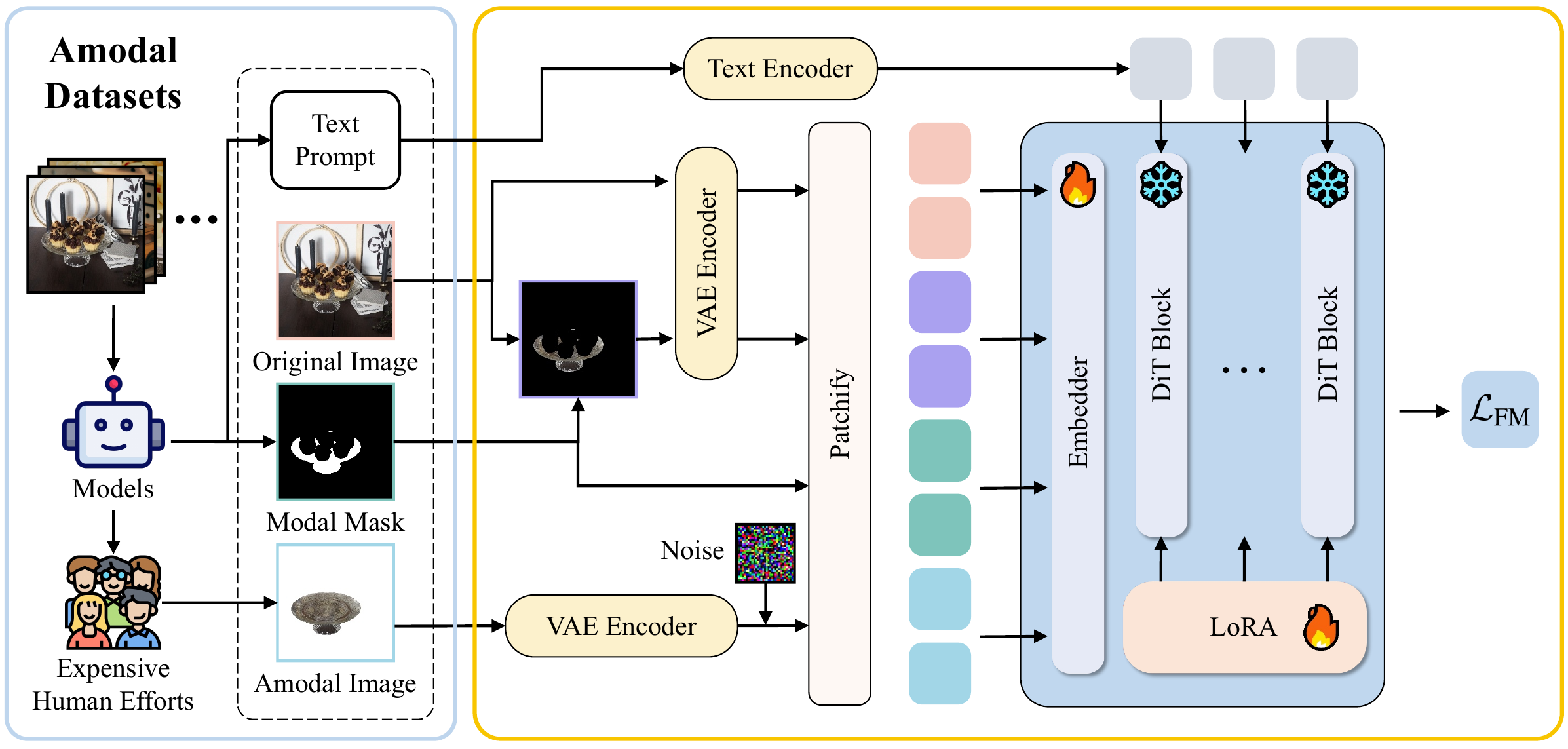}
    \caption{
    We adapt the FLUX.1-Fill model for amodal completion and fine-tune it with the standard diffusion training loss.
    }
    \label{fig:pretrain}
\end{figure*}

\subsection{Amodal Completion}

Amodal completion aims to infer complete object content from partial observations. Training-based methods learn completion priors from annotated data~\cite{zhu2017semantic, qi2019amodal}, self-supervision~\cite{zhan2020self}, or diffusion models~\cite{ozguroglu2024pix2gestalt, li2025synergyamodal}, including two-stage pipelines~\cite{zhou2021human, zhan2020self} and unified diffusion-based models~\cite{zhan2024amodal, ozguroglu2024pix2gestalt, li2025synergyamodal}. However, they are fundamentally constrained by the scarcity of real-world amodal annotations, which forces reliance on synthetic data and poor generalization; even SynergyAmodal~\cite{li2025synergyamodal} suffers from prohibitive construction costs and limited scale. Training-free methods~\cite{xu2024amodal, ao2025open, fan2025multi} avoid this via progressive inpainting with pre-trained foundation models, but incur heavy computation and error accumulation. These limitations motivate a fast, high-quality model that avoids costly amodal ground truth.

\subsection{Diffusion Models}

Diffusion models dominate high-quality image synthesis, evolving from UNet-based DDPM~\cite{ho2020denoising} to Transformer designs such as DiT~\cite{peebles2023scalable}; latent diffusion~\cite{rombach2022high} improves efficiency in a compressed space, and models like FLUX~\cite{flux2024} combine Transformer backbones with flow matching. Their strong prior has been adapted to editing~\cite{brooks2023instructpix2pix}, inpainting~\cite{avrahami2023blended}, and other tasks~\cite{blattmann2023stable, ke2024repurposing, poole2022dreamfusion}.

\subsection{Diffusion Distillation}

Diffusion models require many denoising steps, so distillation methods train students to approximate a teacher in fewer steps, e.g., Progressive Distillation~\cite{salimans2022progressive}, Adversarial Distillation~\cite{sauer2024adversarial, sauer2024fast}, Rectified Flow~\cite{esser2024scaling, liu2022flow}, and Consistency Distillation~\cite{song2023consistency, luo2023latent}. Distribution Matching Distillation (DMD)~\cite{yin2024one} trains a one-step generator by minimizing the KL divergence between the data and generator distributions, and DMD2~\cite{yin2024improved} adds GAN losses~\cite{goodfellow2014generative} and extends to multi-step generators. Because DMD needs no ground-truth data and supports heterogeneous teachers, it suits our setting. A related line distills several teachers in a single objective: Turbo3D~\cite{hu2025turbo3d} combines a structural and a single-view teacher with DMD for four-step 3D generation, but applies both objectives simultaneously. We instead assign the teachers to disjoint noise ranges, so the student matches a different teacher distribution per stage.

\section{Methods}

\begin{figure*}[!t]
    \centering
    \includegraphics[width=1\linewidth]{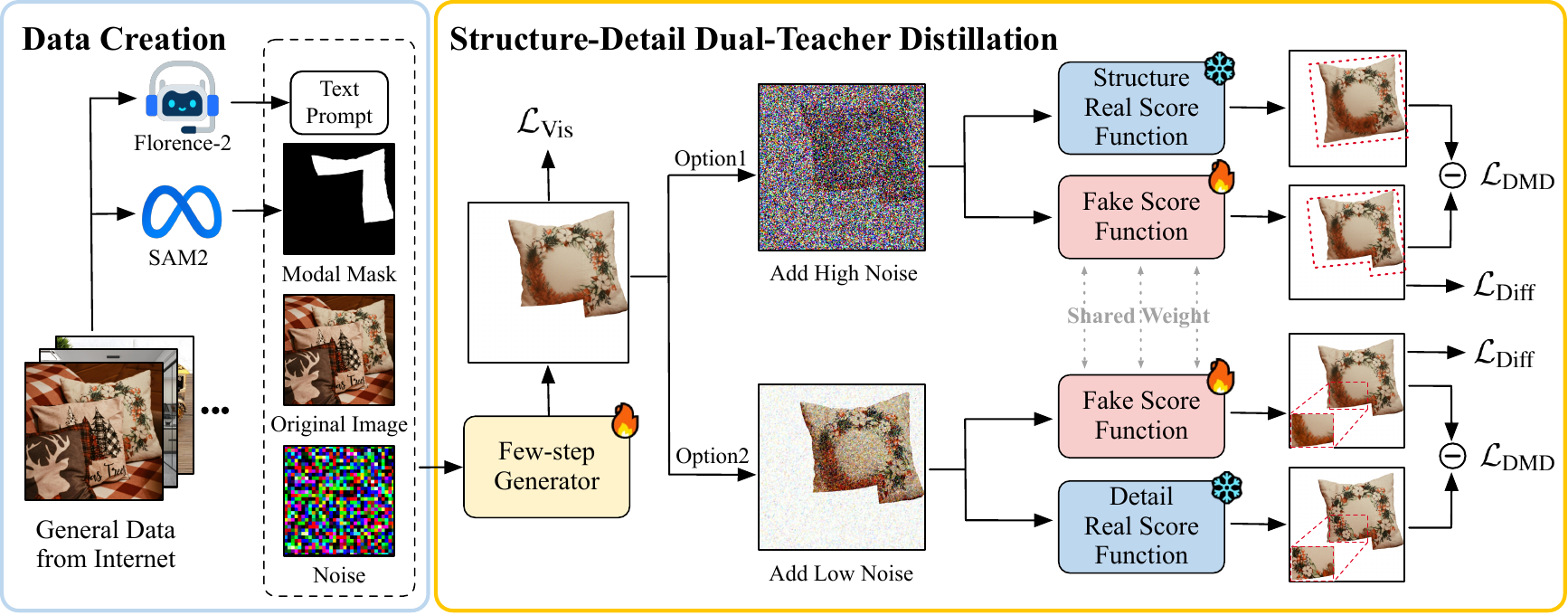}
    \caption{
    \textbf{Structure-and-Detail Dual-Teacher Distillation Pipeline.} 
    Our framework distills two complementary teacher diffusion models into a unified few-step diffusion transformer for amodal completion. Training data can be collected from general Internet images without ground-truth amodal annotations: text prompts and visible masks are automatically obtained using off-the-shelf models (e.g., Florence-2 and SAM2). The student learns global object structure from the Structure Teacher at high noise levels and fine details from the Detail Teacher at low noise levels, enabling fast and photorealistic amodal completion. The two supervision paths (Option1/Option2) correspond to the high- and low-noise regimes selected by NATR.
    }
    \label{fig:pipeline}
\end{figure*}

\subsection{Problem Formulation and Overview}

Given an input image $x$, a binary mask $m$ indicating the visible region of a target instance, and an optional text prompt $c$, the objective of amodal completion is to produce an RGBA image $I_{\text{RGBA}}$ representing the complete instance. The RGB channels capture the predicted appearance for both visible and occluded regions, while the alpha channel delineates the full object mask. The task is formally defined as:
\begin{equation}\begin{aligned}
    I_{\text{RGBA}} = f_\theta(x, m, c)
\end{aligned}\end{equation}
where $f_\theta$ represents the amodal completion model.

Our approach addresses two key challenges: the inherent trade-off between structural completion ability and generative fidelity, and the reliance on costly paired amodal annotations. We first construct a Structure Teacher by fine-tuning a pre-trained inpainting model, which acquires amodal awareness but sacrifices fine-grained detail quality. We then introduce a Structure-and-Detail Dual-Teacher Distillation framework, which transfers complementary strengths from the Structure Teacher and the original generative model into a unified student. The student distillation stage requires no paired amodal annotations and can leverage large-scale unlabeled web images. A Noise-Adaptive Teacher Routing strategy further enables the student to prioritize structural completion at high noise levels and detail refinement at low noise levels, yielding few-step amodal completion with visual quality comparable to multi-step diffusion models.

\subsection{Pre-training the Structure Teacher}
\label{sec:method1}

To establish robust geometric and appearance priors for amodal completion, we develop a dedicated Structure Teacher. This teacher is based on FLUX.1-Fill~\cite{flux2024}, an advanced flow-matching inpainting model, which we adapt through two key modifications: integrating the full image as an additional condition into the transformer's embedder layer and incorporating LoRA layers (rank=64) for efficient fine-tuning, as depicted in Fig.~\ref{fig:pretrain}. The fine-tuning is performed on the SynergyAmodal16K~\cite{li2025synergyamodal}, which provides pseudo-ground-truth amodal annotations, enabling the model to learn reliable structural priors.

For an input image $x$ with visible mask $m$, let $x_0$ denote the target amodal image of the complete object. We construct the noisy sample as $x_t=(1-t)x_0+t\epsilon$, where the timestep $t$ is drawn from $[0, 1]$ and $\epsilon \sim \mathcal{N}(\mathbf{0}, \mathbf{I})$. The observed modal image is defined as $x_m=x\odot m$ and the teacher is subsequently optimized with the standard flow matching objective~\cite{lipman2022flow}:

\begin{equation}\begin{aligned}
    \mathcal{L}_{\text{FM}}(\theta)=\mathbb{E}_{t,x_0,\epsilon}||v_\theta(x_t,x_m,m,x,t)-(\epsilon-x_0)||_2^2
\end{aligned}\end{equation}

where $v_\theta$ predicts the velocity field conditioned on $x_m$, $m$, $x$, and $t$. To enable comprehensive RGBA output, particularly for precise instance masks, we follow SynergyAmodal~\cite{li2025synergyamodal} by training a lightweight decoder. This decoder operates on the teacher's latent features, ensuring end-to-end amodal completion with detailed alpha channel generation.

\subsection{Structure-and-Detail Dual-Teacher Distillation}
\label{sec:method2}

While the pre-trained Structure Teacher can reconstruct occluded regions, its fidelity and inference efficiency remain limited: it often produces blurry results with little fine-grained detail, and it inherits the multi-step nature of the base flow-matching model, which precludes interactive use.

To address these bottlenecks, we introduce a Structure-and-Detail Dual-Teacher Distillation framework, which leverages complementary knowledge from two teacher models: a pre-trained \textbf{Structure Teacher} and a high-fidelity \textbf{Detail Teacher} (the original FLUX.1-Fill model). The goal is to train a student model, architecturally identical to the Structure Teacher, capable of generating crisp, photorealistic amodal completions in far fewer inference steps.

Importantly, the student distillation stage itself requires no paired amodal annotations. Training data can be collected from general web images, where auxiliary signals such as text descriptions and visible masks are automatically derived using off-the-shelf models (e.g., Florence-2~\cite{xiao2024florence} and SAM2~\cite{ravi2024sam}).

To integrate the two teachers, we build on the established observation~\cite{balaji2022ediff, reuss2025efficient} that high noise levels govern global object structure while low noise levels refine photorealistic texture. We therefore propose Noise-Adaptive Teacher Routing (NATR), which routes supervision by noise level: the Structure Teacher guides high-noise stages to recover complete object structures, while the Detail Teacher supervises low-noise stages to refine fine details. Fig.~\ref{fig:pipeline} illustrates the pipeline.

The Dual-Teacher Distillation objective, which implements the NATR strategy, is formulated as:

\begin{equation}\begin{aligned}
    \mathcal{L}_{\text{DTD}}
    &= \lambda_{\text{structure}} \mathbb{E}_{t\in T_{\text{structure}}} \Big[D_{\text{KL}}(p_{\text{fake}}(x_t)||p_{\text{real}}^{\text{structure}}(x_t))\Big] \\
    &+ \lambda_{\text{detail}} \mathbb{E}_{t\in 
    T_{\text{detail}}} \Big[D_{\text{KL}}(p_{\text{fake}}(x_t)||p_{\text{real}}^{\text{detail}}(x_t))\Big]
\end{aligned}\end{equation}

where $p_{\text{fake}}(x_t)$ denotes the distribution of the distilled student's output, while $p_{\text{real}}^{\text{structure}}(x_t)$ and $p_{\text{real}}^{\text{detail}}(x_t)$ are the target distributions defined by the Structure Teacher and the Detail Teacher. $T_\text{structure}$ and $T_\text{detail}$ are the high- and low-noise timestep sets, and the coefficients are set accordingly: for large $t$ we set $\lambda_\text{structure}=1$ and $\lambda_\text{detail}=0$, and for small $t$ we set $\lambda_\text{structure}=0$ and $\lambda_\text{detail}=1$.

In practice, following DMD~\cite{yin2024one}, we do not evaluate this divergence explicitly. The real and fake score models estimate the teacher and student scores, respectively, and the student is updated using the difference between their denoised predictions; the fake score model is trained on detached student outputs with the standard flow-matching loss. The student and the fake score model are updated in an alternating 1:5 ratio. The Detail Teacher is conditioned on the VAE-encoded visible instance $x\odot m$, the inpainting mask $1-m$, and the text prompt, whereas the Structure Teacher and the student additionally receive the latent of the original image; image conditions are concatenated with the noisy latent, and text is encoded separately. Distribution matching is performed in the RGB latent space, the alpha channel is excluded, and the student reuses the alpha decoder of the Structure Teacher. The noise ranges assigned to the two teachers are separated at $\sigma=0.759$, i.e., timestep 500 of the 1000-step schedule before shifting.

To ensure the fidelity of the visible regions and maintain consistency with the original input, we additionally introduce a simple L2 loss on the unoccluded parts. This ensures that the student's generated output $\hat{x}_0$ remains consistent with the input image $x$ in the visible region:

\begin{equation}\begin{aligned}
    \mathcal{L}_{\text{Vis}}=||x\odot m - \hat{x}_0\odot m||_2^2
\end{aligned}\end{equation}

where $\odot$ denotes element-wise multiplication, and $m$ is the visible mask.

The final objective for distillation is therefore:

\begin{equation}\begin{aligned}
    \mathcal{L}=\mathcal{L}_{\text{DTD}} + \lambda \mathcal{L}_{\text{Vis}}
\end{aligned}\end{equation}

where $\lambda$ weights the visible-region term relative to the dual-teacher distribution matching; we set $\lambda=0.1$ in all experiments.

Through the optimization of this objective, our student network learns to generate accurate, photorealistic RGBA amodal completion results in a minimal number of inference steps. The NATR strategy effectively balances structural accuracy and photographic detail, producing visually consistent amodal outputs.

\section{Experiments}

\subsection{Settings}

\noindent
\textbf{Datasets and Benchmarks.} We pre-train the Structure Teacher on SynergyAmodal16K~\cite{li2025synergyamodal}, a dataset providing paired visible and amodal annotations for 16K instances. For distillation, we construct a large-scale unlabeled data pool by sourcing 537K images from LAION~\cite{schuhmann2022laion} with a shorter side of at least 1024 pixels. Dense captions are generated using Florence-2~\cite{xiao2024florence}, while SAM2~\cite{ravi2024sam} extracts instance masks, yielding 1.78M training instances. With a global batch size of 2 and 30K student updates, distillation performs about 60K sample presentations (roughly 3.4\% of this pool); the 1.78M figure therefore describes the sampling pool rather than the number of distinct instances used. For evaluation, we report results on COCOA~\cite{zhu2017semantic} (referred to as COCO-A in Tab.~\ref{tab:quantitative3}), on BSDSA, and on the benchmark of Ao et al.~\cite{ao2025open}. The latter provides only category labels, so we obtain instance masks with SAM3~\cite{carion2025sam}, excluding its LAION subset due to unreliable original URLs. Training images come from LAION, whereas evaluation uses COCOA, BSDSA, and the non-LAION subset of the Ao et al. benchmark.

\noindent
    \textbf{Baselines.} We evaluate against state-of-the-art baselines spanning training-free and training-based approaches. We consider OWAAC\cite{ao2025open} and Multi-Agent\cite{fan2025multi} to be representative training-free methods that achieve amodal completion without requiring explicit model training. On the other hand, we benchmark against training-based methods such as Pix2Gestalt\cite{ozguroglu2024pix2gestalt} and SynergyAmodal\cite{li2025synergyamodal}, which leverage pre-training and supervised learning to enhance performance. This comparison provides a holistic evaluation of our model across diverse methodological paradigms.

\noindent
\textbf{Metrics.} We employ a multi-faceted evaluation approach. Mask-level accuracy is measured via Mean Intersection-over-Union (mIoU) between predicted amodal masks and ground-truth full-instance masks. Perceptual realism is assessed using Fréchet Inception Distance (FID)~\cite{heusel2017gans}. Following Ao et al.~\cite{ao2025open}, we further evaluate quality and consistency by comparing reconstructed regions with original inputs, employing CLIP score~\cite{radford2021learning} for semantic alignment, LPIPS~\cite{zhang2018unreasonable} and VGG16 feature similarity~\cite{gatys2016image} for perceptual consistency, and SSIM~\cite{wang2004image} for structural similarity. For FID, the reference set consists of fully visible COCOA and BSDSA instances. All compared outputs are extracted on a white background, cropped to the square bounding box of the object mask, and resized to $1024\times 1024$. On the Ao et al. benchmark, outputs are composited at their original locations and cropped by the amodal mask; visible pixels are never copied. All reported numbers come from a single training run. Collectively, these metrics provide a robust and comprehensive characterization of amodal completion's structural accuracy and visual realism.

\begin{table}[!t]
    \centering
    \setlength{\tabcolsep}{3pt}
    \begin{tabular}{lccc}
        \toprule
        Method & Time (s) $\downarrow$ & Steps $\downarrow$ & Resolution \\
        \midrule
        Pix2Gestalt & 2.71 & 50 & $256\times 256$\\
        OWAAC & 51.82 & 50 & $512\times 512$\\
        SynergyAmodal & 2.41 & 50 & $512\times 512$ \\
        Multi-Agent & 29.43 & 28 & $1024\times 1024$\\
        \midrule
        Structure Teacher & 36.14 & 50 & $1024\times 1024$\\
        \midrule
        \textbf{Ours} & 3.67 & 4 & $1024\times 1024$\\
        \bottomrule
    \end{tabular}
    \caption{Comparison of inference efficiency and computational resources for amodal completion. (All inference times measured on a single A100 GPU).}
    \label{tab:quantitative1}
\end{table}

\begin{table}[!t]
    \centering
    \setlength{\tabcolsep}{4pt}
    \begin{tabular}{lcccc}
        \toprule
        % --- Header Rows ---
        \multirow{2}{*}{Method} & \multicolumn{2}{c}{COCOA} & \multicolumn{2}{c}{BSDSA} \\
        & mIoU(\%)$\uparrow$ & FID$\downarrow$ & mIoU(\%)$\uparrow$& FID$\downarrow$ \\
        \midrule
        Pix2Gestalt&74.1&13.6&80.6&39.8\\
        OWAAC&63.3&30.5&59.5&54.1\\
        SynergyAmodal&77.5&9.5&74.2&34.3\\
        \midrule
        \textbf{Ours}& \bf 84.7 & \bf 8.3 & \bf 88.3 & \bf 32.2 \\
        \bottomrule
    \end{tabular}
    \caption{Quantitative comparison on COCOA and BSDSA.}
    \label{tab:quantitative2}
\end{table}

\begin{table*}[!t] 
  \centering
  \begin{tabular}{@{}llcccc@{}} 
      \toprule
      % --- Header Rows ---
      \multirow{3}{*}{Dataset} & \multirow{3}{*}{Method} & Class & Visual & Semantic & Structural \\
      & & Relevance & Consistency & Consistency & Consistency \\
      \cmidrule(lr){3-3} \cmidrule(lr){4-4} \cmidrule(lr){5-5} \cmidrule(lr){6-6}
      & & CLIP $\uparrow$ & LPIPS $\downarrow$ & Feature Sim. $\uparrow$ & SSIM $\uparrow$ \\
      \midrule
      \multirow{5}{*}{VG} 
        & Pix2Gestalt & 26.242 & 0.367 & 0.613 & 0.647 \\
        & OWAAC & 28.582 & 0.310 & 0.626 & 0.680 \\ 
        & SynergyAmodal & \underline{28.667} & 0.238 & 0.731 & 0.768 \\ 
        & Multi-Agent & 28.467 & \underline{0.206} & \underline{0.747} & \underline{0.829} \\ 
        & \textbf{Ours} & \textbf{28.789} & \textbf{0.191} & \textbf{0.765} & \textbf{0.832} \\ 
      \midrule
      \multirow{5}{*}{COCO-A}
        & Pix2Gestalt & 25.208 & 0.407 & 0.585 & 0.641 \\
        & OWAAC& 27.078 & 0.339 & 0.599 & 0.679 \\ 
        & SynergyAmodal & \underline{27.683} & 0.279 & 0.691 & 0.753 \\ 
        & Multi-Agent & 27.582 & \textbf{0.216} & \textbf{0.734} & \textbf{0.830} \\ 
        & \textbf{Ours} & \textbf{27.976} & \underline{0.233} & \underline{0.725} & \underline{0.812} \\ 
      \midrule
      \multirow{5}{*}{Free Images} 
        & Pix2Gestalt & 27.314 & 0.355 & 0.674 & 0.679 \\
        & OWAAC & 28.821 & 0.267 & 0.682 & 0.746 \\ 
        & SynergyAmodal & 28.977 & 0.238 & \underline{0.756} & 0.775 \\ 
        & Multi-Agent & \underline{28.987} & \underline{0.208} & 0.749 & \underline{0.843} \\
        & \textbf{Ours} & \textbf{29.191} & \textbf{0.183} & \textbf{0.787} & \textbf{0.857} \\ 
      \bottomrule
    \end{tabular}
  \caption{Quantitative comparison on the Ao et al. benchmark. All metrics compare the completed instance with the original visible observation, and thus measure consistency rather than hidden-region plausibility. $\uparrow$: higher is better, $\downarrow$: lower is better. The best result on each metric is set in bold and the second best is underlined.}
  \label{tab:quantitative3}
\end{table*}

\subsection{Quantitative Comparison}

\noindent
\textbf{Inference Efficiency.} We compare inference time in Tab.~\ref{tab:quantitative1}. Training-free methods such as OWAAC rely on iterative refinement and are slow, while Multi-Agent depends on external GPT-4o API~\cite{hurst2024gpt} calls; training-based methods are faster but operate at lower resolutions. Our model is end-to-end, needs no external API, and produces $1024\times1024$ outputs in 4 steps (3.67~s), i.e., $\mathbf{12.5\times}$ fewer denoising steps than a standard 50-step pipeline. Against the 50-step Structure Teacher at the same resolution, wall-clock time drops from 36.14~s to 3.67~s ($9.85\times$); baseline timings are measured at their native resolutions and are therefore not directly comparable.

\noindent
\textbf{Structural Accuracy and Visual Quality.} Following~\cite{li2025synergyamodal}, we evaluate on COCOA and BSDSA with mIoU and FID. As shown in Tab.~\ref{tab:quantitative2}, our model attains the best mIoU and FID on both benchmarks (84.7\% / 8.3 on COCOA, 88.3\% / 32.2 on BSDSA). Multi-Agent is omitted here, as evaluating it on the extensive instances of these datasets would incur prohibitive API costs.

\noindent
\textbf{Overall Image Quality.} Following~\cite{ao2025open}, we further assess completed image quality. For fairness we harmonize presentation: our model composites the recovered instance at its original location and crops tightly around the amodal mask, following the convention of the baselines that operate within the original boundary. As shown in Tab.~\ref{tab:quantitative3}, our model is best on most metrics for VG and Free Images, whereas Multi-Agent is stronger on several COCO-A perceptual metrics, so ours offers a better quality--cost balance.

\subsection{Qualitative Comparison}

\begin{figure*}[tb]
    \centering
    \includegraphics[width=0.92\linewidth]{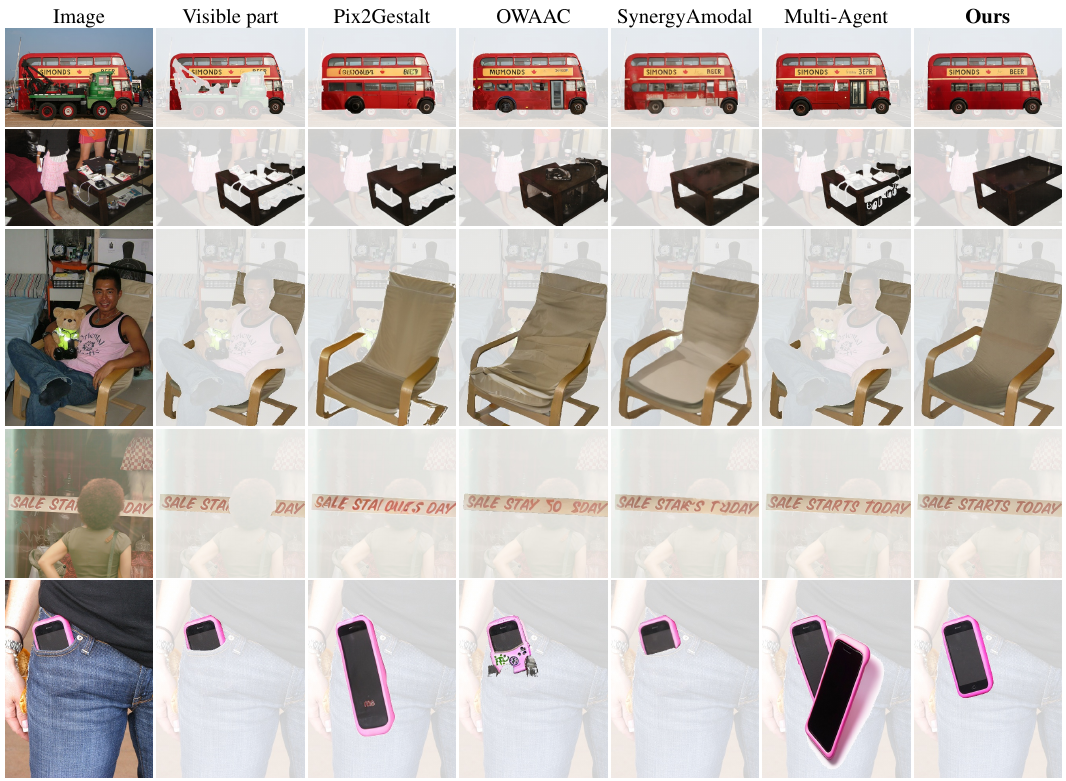}
    \caption{Qualitative comparison across different methods.}
    \label{fig:qualitative}
\end{figure*}

We compare qualitatively in Fig.~\ref{fig:qualitative}. Training-free approaches, despite avoiding retraining, involve complex multi-stage pipelines that are prone to error accumulation. OWAAC leaves visible artifacts where structural inference is intricate, and Multi-Agent, relying on external models for occlusion reasoning, fills semantically inconsistent content when occluders are complex. Training-based methods also have shortcomings: Pix2Gestalt operates at $256\times256$ resolution, producing noticeable distortions, while SynergyAmodal, though higher-resolution, is limited by its VAE's reconstruction precision, failing to preserve fine details such as text or facial features. Our model preserves the visible regions and produces structurally coherent, photorealistic content for the occluded areas.

\begin{table}[!t]
    \centering
    \setlength{\tabcolsep}{4pt}
        \begin{tabular}{lcccc}
            \toprule
            % --- Header Rows ---
            \multirow{2}{*}{Method} & \multicolumn{2}{c}{COCOA} & \multicolumn{2}{c}{BSDSA} \\
            & mIoU(\%)$\uparrow$ & FID$\downarrow$ & mIoU(\%)$\uparrow$& FID$\downarrow$ \\
            
            \midrule

            ST &81.0&10.9&80.7&36.7\\
            ST-Distill &81.9&8.7&86.9&33.1\\
            ST+DT&74.9&8.5&80.8&32.7\\
            
            \midrule
            
            \textbf{DTD-Amodal}& \bf 84.7 & \bf 8.3 & \bf 88.3 & \bf 32.2 \\
            \bottomrule
        \end{tabular}
    \caption{Quantitative ablation study on COCOA and BSDSA. ST: pre-trained Structure Teacher. ST-Distill: student distilled from Structure Teacher only. ST+DT: student distilled from both Structure and Detail Teachers without NATR. DTD-Amodal: student distilled from both teachers with NATR.}
    \label{tab:ablation}
\end{table}

\subsection{Ablation Study}

\begin{figure}[!t]
    \centering
    \includegraphics[width=1\linewidth]{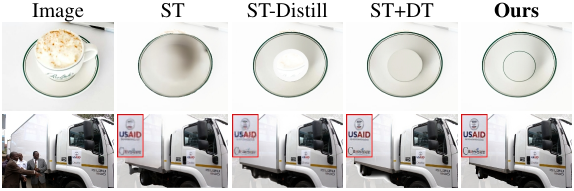}
    \caption{Qualitative ablation study.}
    \label{fig:ablation}
\end{figure}

\noindent
\textbf{Effectiveness of Dual-Teacher Distillation.} We ablate the overall framework in Tab.~\ref{tab:ablation} and Fig.~\ref{fig:ablation}. Across all benchmarks, DTD-Amodal outperforms both the Structure Teacher (ST) and the single-teacher student (ST-Distill) in structural accuracy and FID. Adding the Detail Teacher to structure-only distillation is therefore what brings the improvement, confirming the value of dual-teacher supervision. The FID scores follow the same ordering, reaching 8.3 and 32.2 on COCOA and BSDSA, respectively.

\noindent
\textbf{Effectiveness of NATR.} As shown in Tab.~\ref{tab:ablation}, ST+DT applies both teachers uniformly across all noise levels and falls below the Structure Teacher on structure (74.9\% vs. 81.0\% mIoU on COCOA), indicating that naive joint supervision introduces conflicting objectives. NATR instead separates the two teachers across noise stages, improving mIoU over ST by 3.7 and 7.6 points on COCOA and BSDSA at the same 4-step budget. The routing threshold is fixed at $\sigma=0.759$; we did not sweep it, and a systematic study of this boundary is left to future work.

\section{Conclusion}

In this work, we introduce DTD-Amodal, a Structure-and-Detail Dual-Teacher Distillation framework for fast, high-quality amodal completion. Distilling complementary knowledge from a Structure Teacher and a Detail Teacher resolves the tension between structural completion and generative fidelity; NATR routes supervision by noise level, so the student learns global structure at high noise and refines details at low noise. The student distillation stage needs no paired amodal annotations and can use unlabeled web images, and the model completes occlusions in 4 inference steps with flexible text-guided control. A limitation is that hidden-region quality is not evaluated directly: our metrics capture mask accuracy, distributional realism, and consistency with the visible observation. Future work may integrate more explicit reasoning for more coherent completion.

\section*{Acknowledgments}

This work was supported by the New Generation Artificial Intelligence-National Science and Technology Major Project (No. 2025ZD0122703), the National Science Fund for Distinguished Young Scholars (No. 62525605, No. 62625601), the National Natural Science Foundation of China (No. U25B2066, No. U22B2051, and No.62302411), and the Xiamen Municipal Science and Technology Bureau, China (No. 3502ZC-QXT2024009).

{\small
\bibliography{aaai2027}

@inproceedings{yin2026qwen,
 author = {Yin, Shengming and Zhang, Zekai and Tang, Zecheng and Gao, Kaiyuan and Xu, Xiao and Yan, Kun and Li, Jiahao and Chen, Yilei and Chen, Yuxiang and Shum, Heung-Yeung and others},
 booktitle = {Proceedings of the IEEE/CVF Conference on Computer Vision and Pattern Recognition},
 pages = {16196--16205},
 title = {Qwen-image-layered: Towards inherent editability via layer decomposition},
 year = {2026}
}

@misc{yao2502cast,
 author = {Yao, Kaixin and Zhang, Longwen and Yan, Xinhao and Zeng, Yan and Zhang, Qixuan and Yang, Wei and Xu, Lan and Gu, Jiayuan and Yu, Jingyi},
 title = {{CAST}: Component-Aligned 3D Scene Reconstruction from an RGB Image},
 year = {2025},
 eprint = {2502.12894},
 archivePrefix = {arXiv}
}

@misc{balaji2022ediff,
 author = {Balaji, Yogesh and Nah, Seungjun and Huang, Xun and Vahdat, Arash and Song, Jiaming and Zhang, Qinsheng and Kreis, Karsten and Aittala, Miika and Aila, Timo and Laine, Samuli and others},
 title = {{eDiff-I}: Text-to-Image Diffusion Models with an Ensemble of Expert Denoisers},
 year = {2022},
 eprint = {2211.01324},
 archivePrefix = {arXiv}
}

@inproceedings{reuss2025efficient,
 author = {Reuss, Moritz and Pari, Jyothish and Agrawal, Pulkit and Lioutikov, Rudolf},
 booktitle = {International Conference on Learning Representations},
 pages = {17247--17275},
 title = {Efficient diffusion transformer policies with mixture of expert denoisers for multitask learning},
 volume = {2025},
 year = {2025}
}

@inproceedings{zhu2017semantic,
 author = {Yan Zhu and
Yuandong Tian and
Dimitris N. Metaxas and
Piotr Doll{\'{a}}r},
 bibsource = {dblp computer science bibliography, https://dblp.org},
 booktitle = {2017 {IEEE} Conference on Computer Vision and Pattern Recognition,
{CVPR} 2017, Honolulu, HI, USA, July 21-26, 2017},
 doi = {10.1109/CVPR.2017.320},
 pages = {3001--3009},
 publisher = {{IEEE} Computer Society},
 title = {Semantic Amodal Segmentation},
 url = {https://doi.org/10.1109/CVPR.2017.320},
 year = {2017}
}

@inproceedings{qi2019amodal,
 author = {Lu Qi and
Li Jiang and
Shu Liu and
Xiaoyong Shen and
Jiaya Jia},
 bibsource = {dblp computer science bibliography, https://dblp.org},
 booktitle = {{IEEE} Conference on Computer Vision and Pattern Recognition, {CVPR}
2019, Long Beach, CA, USA, June 16-20, 2019},
 doi = {10.1109/CVPR.2019.00313},
 pages = {3014--3023},
 publisher = {Computer Vision Foundation / {IEEE}},
 title = {Amodal Instance Segmentation With {KINS} Dataset},
 url = {http://openaccess.thecvf.com/content\_CVPR\_2019/html/Qi\_Amodal\_Instance\_Segmentation\_With\_KINS\_Dataset\_CVPR\_2019\_paper.html},
 year = {2019}
}

@inproceedings{zhou2021human,
 author = {Qiang Zhou and
Shiyin Wang and
Yitong Wang and
Zilong Huang and
Xinggang Wang},
 bibsource = {dblp computer science bibliography, https://dblp.org},
 booktitle = {{IEEE} Conference on Computer Vision and Pattern Recognition, {CVPR}
2021, virtual, June 19-25, 2021},
 doi = {10.1109/CVPR46437.2021.00369},
 pages = {3691--3701},
 publisher = {Computer Vision Foundation / {IEEE}},
 title = {Human De-Occlusion: Invisible Perception and Recovery for Humans},
 url = {https://openaccess.thecvf.com/content/CVPR2021/html/Zhou\_Human\_De-Occlusion\_Invisible\_Perception\_and\_Recovery\_for\_Humans\_CVPR\_2021\_paper.html},
 year = {2021}
}

@inproceedings{zhan2020self,
 author = {Xiaohang Zhan and
Xingang Pan and
Bo Dai and
Ziwei Liu and
Dahua Lin and
Chen Change Loy},
 bibsource = {dblp computer science bibliography, https://dblp.org},
 booktitle = {2020 {IEEE/CVF} Conference on Computer Vision and Pattern Recognition,
{CVPR} 2020, Seattle, WA, USA, June 13-19, 2020},
 doi = {10.1109/CVPR42600.2020.00384},
 pages = {3783--3791},
 publisher = {{IEEE}},
 title = {Self-Supervised Scene De-Occlusion},
 url = {https://doi.org/10.1109/CVPR42600.2020.00384},
 year = {2020}
}

@inproceedings{zhan2024amodal,
 author = {Guanqi Zhan and
Chuanxia Zheng and
Weidi Xie and
Andrew Zisserman},
 bibsource = {dblp computer science bibliography, https://dblp.org},
 booktitle = {{IEEE/CVF} Conference on Computer Vision and Pattern Recognition,
{CVPR} 2024, Seattle, WA, USA, June 16-22, 2024},
 doi = {10.1109/CVPR52733.2024.02645},
 pages = {28003--28013},
 publisher = {{IEEE}},
 title = {Amodal Ground Truth and Completion in the Wild},
 url = {https://doi.org/10.1109/CVPR52733.2024.02645},
 year = {2024}
}

@inproceedings{ozguroglu2024pix2gestalt,
 author = {Ege Ozguroglu and
Ruoshi Liu and
D{\'{\i}}dac Sur{\'{\i}}s and
Dian Chen and
Achal Dave and
Pavel Tokmakov and
Carl Vondrick},
 bibsource = {dblp computer science bibliography, https://dblp.org},
 booktitle = {{IEEE/CVF} Conference on Computer Vision and Pattern Recognition,
{CVPR} 2024, Seattle, WA, USA, June 16-22, 2024},
 doi = {10.1109/CVPR52733.2024.00377},
 pages = {3931--3940},
 publisher = {{IEEE}},
 title = {pix2gestalt: Amodal Segmentation by Synthesizing Wholes},
 url = {https://doi.org/10.1109/CVPR52733.2024.00377},
 year = {2024}
}

@inproceedings{li2025synergyamodal,
 author = {Li, Xinyang and Yi, Chengjie and Lai, Jiawei and Lin, Mingbao and Qu, Yansong and Zhang, Shengchuan and Cao, Liujuan},
 booktitle = {Proceedings of the 33rd ACM International Conference on Multimedia},
 pages = {9444--9453},
 title = {Synergyamodal: Deocclude anything with text control},
 year = {2025}
}

@inproceedings{xu2024amodal,
 author = {Katherine Xu and
Lingzhi Zhang and
Jianbo Shi},
 bibsource = {dblp computer science bibliography, https://dblp.org},
 booktitle = {{IEEE/CVF} Conference on Computer Vision and Pattern Recognition,
{CVPR} 2024, Seattle, WA, USA, June 16-22, 2024},
 doi = {10.1109/CVPR52733.2024.00869},
 pages = {9099--9109},
 publisher = {{IEEE}},
 title = {Amodal Completion via Progressive Mixed Context Diffusion},
 url = {https://doi.org/10.1109/CVPR52733.2024.00869},
 year = {2024}
}

@inproceedings{ao2025open,
 author = {Ao, Jiayang and Jiang, Yanbei and Ke, Qiuhong and Ehinger, Krista A},
 booktitle = {Proceedings of the Computer Vision and Pattern Recognition Conference},
 pages = {6490--6499},
 title = {Open-world amodal appearance completion},
 year = {2025}
}

@inproceedings{fan2025multi,
 author = {Fan, Hongxing and Wang, Lipeng and Chen, Haohua and Huang, Zehuan and Wu, Jiangtao and Sheng, Lu},
 booktitle = {Proceedings of the 33rd ACM International Conference on Multimedia},
 pages = {9911--9919},
 title = {Multi-Agent Amodal Completion: Direct Synthesis with Fine-Grained Semantic Guidance},
 year = {2025}
}

@inproceedings{ho2020denoising,
 author = {Jonathan Ho and
Ajay Jain and
Pieter Abbeel},
 bibsource = {dblp computer science bibliography, https://dblp.org},
 booktitle = {Advances in Neural Information Processing Systems 33: Annual Conference
on Neural Information Processing Systems 2020, NeurIPS 2020, December
6-12, 2020, virtual},
 editor = {Hugo Larochelle and
Marc'Aurelio Ranzato and
Raia Hadsell and
Maria{-}Florina Balcan and
Hsuan{-}Tien Lin},
 title = {Denoising Diffusion Probabilistic Models},
 url = {https://proceedings.neurips.cc/paper/2020/hash/4c5bcfec8584af0d967f1ab10179ca4b-Abstract.html},
 year = {2020}
}

@inproceedings{peebles2023scalable,
 author = {William Peebles and
Saining Xie},
 bibsource = {dblp computer science bibliography, https://dblp.org},
 booktitle = {{IEEE/CVF} International Conference on Computer Vision, {ICCV} 2023,
Paris, France, October 1-6, 2023},
 doi = {10.1109/ICCV51070.2023.00387},
 pages = {4172--4182},
 publisher = {{IEEE}},
 title = {Scalable Diffusion Models with Transformers},
 url = {https://doi.org/10.1109/ICCV51070.2023.00387},
 year = {2023}
}

@inproceedings{rombach2022high,
 author = {Rombach, Robin and Blattmann, Andreas and Lorenz, Dominik and Esser, Patrick and Ommer, Bj{\"o}rn},
 booktitle = {Proceedings of the IEEE/CVF conference on computer vision and pattern recognition},
 pages = {10684--10695},
 title = {High-resolution image synthesis with latent diffusion models},
 year = {2022}
}

@misc{flux2024,
 author = {Black Forest Labs},
 howpublished = {\url{https://github.com/black-forest-labs/flux}},
 title = {FLUX},
 year = {2024}
}

@inproceedings{brooks2023instructpix2pix,
 author = {Tim Brooks and
Aleksander Holynski and
Alexei A. Efros},
 bibsource = {dblp computer science bibliography, https://dblp.org},
 booktitle = {{IEEE/CVF} Conference on Computer Vision and Pattern Recognition,
{CVPR} 2023, Vancouver, BC, Canada, June 17-24, 2023},
 doi = {10.1109/CVPR52729.2023.01764},
 pages = {18392--18402},
 publisher = {{IEEE}},
 title = {InstructPix2Pix: Learning to Follow Image Editing Instructions},
 url = {https://doi.org/10.1109/CVPR52729.2023.01764},
 year = {2023}
}

@article{avrahami2023blended,
 author = {Avrahami, Omri and Fried, Ohad and Lischinski, Dani},
 journal = {ACM transactions on graphics (TOG)},
 number = {4},
 pages = {1--11},
 publisher = {ACM New York, NY, USA},
 title = {Blended latent diffusion},
 volume = {42},
 year = {2023}
}

@inproceedings{ke2024repurposing,
 author = {Bingxin Ke and
Anton Obukhov and
Shengyu Huang and
Nando Metzger and
Rodrigo Caye Daudt and
Konrad Schindler},
 bibsource = {dblp computer science bibliography, https://dblp.org},
 booktitle = {{IEEE/CVF} Conference on Computer Vision and Pattern Recognition,
{CVPR} 2024, Seattle, WA, USA, June 16-22, 2024},
 doi = {10.1109/CVPR52733.2024.00907},
 pages = {9492--9502},
 publisher = {{IEEE}},
 title = {Repurposing Diffusion-Based Image Generators for Monocular Depth Estimation},
 url = {https://doi.org/10.1109/CVPR52733.2024.00907},
 year = {2024}
}

@misc{blattmann2023stable,
 author = {Blattmann, Andreas and Dockhorn, Tim and Kulal, Sumith and Mendelevitch, Daniel and Kilian, Maciej and Lorenz, Dominik and Levi, Yam and English, Zion and Voleti, Vikram and Letts, Adam and others},
 title = {Stable Video Diffusion: Scaling Latent Video Diffusion Models to Large Datasets},
 year = {2023},
 eprint = {2311.15127},
 archivePrefix = {arXiv}
}

@inproceedings{poole2022dreamfusion,
 author = {Ben Poole and
Ajay Jain and
Jonathan T. Barron and
Ben Mildenhall},
 bibsource = {dblp computer science bibliography, https://dblp.org},
 booktitle = {The Eleventh International Conference on Learning Representations,
{ICLR} 2023, Kigali, Rwanda, May 1-5, 2023},
 publisher = {OpenReview.net},
 title = {DreamFusion: Text-to-3D using 2D Diffusion},
 url = {https://openreview.net/pdf?id=FjNys5c7VyY},
 year = {2023}
}

@inproceedings{salimans2022progressive,
 author = {Tim Salimans and
Jonathan Ho},
 bibsource = {dblp computer science bibliography, https://dblp.org},
 booktitle = {The Tenth International Conference on Learning Representations, {ICLR}
2022, Virtual Event, April 25-29, 2022},
 publisher = {OpenReview.net},
 title = {Progressive Distillation for Fast Sampling of Diffusion Models},
 url = {https://openreview.net/forum?id=TIdIXIpzhoI},
 year = {2022}
}

@inproceedings{sauer2024adversarial,
 author = {Sauer, Axel and Lorenz, Dominik and Blattmann, Andreas and Rombach, Robin},
 booktitle = {European Conference on Computer Vision},
 organization = {Springer},
 pages = {87--103},
 title = {Adversarial diffusion distillation},
 year = {2024}
}

@inproceedings{sauer2024fast,
 author = {Sauer, Axel and Boesel, Frederic and Dockhorn, Tim and Blattmann, Andreas and Esser, Patrick and Rombach, Robin},
 booktitle = {SIGGRAPH Asia 2024 Conference Papers},
 pages = {1--11},
 title = {Fast high-resolution image synthesis with latent adversarial diffusion distillation},
 year = {2024}
}

@inproceedings{esser2024scaling,
 author = {Patrick Esser and
Sumith Kulal and
Andreas Blattmann and
Rahim Entezari and
Jonas M{\"{u}}ller and
Harry Saini and
Yam Levi and
Dominik Lorenz and
Axel Sauer and
Frederic Boesel and
Dustin Podell and
Tim Dockhorn and
Zion English and
Robin Rombach},
 bibsource = {dblp computer science bibliography, https://dblp.org},
 booktitle = {Forty-first International Conference on Machine Learning, {ICML} 2024,
Vienna, Austria, July 21-27, 2024},
 publisher = {OpenReview.net},
 title = {Scaling Rectified Flow Transformers for High-Resolution Image Synthesis},
 url = {https://openreview.net/forum?id=FPnUhsQJ5B},
 year = {2024}
}

@inproceedings{liu2022flow,
 author = {Xingchao Liu and
Chengyue Gong and
Qiang Liu},
 bibsource = {dblp computer science bibliography, https://dblp.org},
 booktitle = {The Eleventh International Conference on Learning Representations,
{ICLR} 2023, Kigali, Rwanda, May 1-5, 2023},
 publisher = {OpenReview.net},
 title = {Flow Straight and Fast: Learning to Generate and Transfer Data with
Rectified Flow},
 url = {https://openreview.net/pdf?id=XVjTT1nw5z},
 year = {2023}
}

@inproceedings{song2023consistency,
 author = {Yang Song and
Prafulla Dhariwal and
Mark Chen and
Ilya Sutskever},
 bibsource = {dblp computer science bibliography, https://dblp.org},
 booktitle = {International Conference on Machine Learning, {ICML} 2023, 23-29 July
2023, Honolulu, Hawaii, {USA}},
 editor = {Andreas Krause and
Emma Brunskill and
Kyunghyun Cho and
Barbara Engelhardt and
Sivan Sabato and
Jonathan Scarlett},
 pages = {32211--32252},
 publisher = {{PMLR}},
 series = {Proceedings of Machine Learning Research},
 title = {Consistency Models},
 url = {https://proceedings.mlr.press/v202/song23a.html},
 volume = {202},
 year = {2023}
}

@misc{luo2023latent,
 author = {Luo, Simian and Tan, Yiqin and Huang, Longbo and Li, Jian and Zhao, Hang},
 title = {Latent Consistency Models: Synthesizing High-Resolution Images with Few-Step Inference},
 year = {2023},
 eprint = {2310.04378},
 archivePrefix = {arXiv}
}

@inproceedings{yin2024one,
 author = {Tianwei Yin and
Micha{\"{e}}l Gharbi and
Richard Zhang and
Eli Shechtman and
Fr{\'{e}}do Durand and
William T. Freeman and
Taesung Park},
 bibsource = {dblp computer science bibliography, https://dblp.org},
 booktitle = {{IEEE/CVF} Conference on Computer Vision and Pattern Recognition,
{CVPR} 2024, Seattle, WA, USA, June 16-22, 2024},
 doi = {10.1109/CVPR52733.2024.00632},
 pages = {6613--6623},
 publisher = {{IEEE}},
 title = {One-Step Diffusion with Distribution Matching Distillation},
 url = {https://doi.org/10.1109/CVPR52733.2024.00632},
 year = {2024}
}

@inproceedings{yin2024improved,
 author = {Tianwei Yin and
Micha{\"{e}}l Gharbi and
Taesung Park and
Richard Zhang and
Eli Shechtman and
Fr{\'{e}}do Durand and
Bill Freeman},
 bibsource = {dblp computer science bibliography, https://dblp.org},
 booktitle = {Advances in Neural Information Processing Systems 38: Annual Conference
on Neural Information Processing Systems 2024, NeurIPS 2024, Vancouver,
BC, Canada, December 10 - 15, 2024},
 editor = {Amir Globersons and
Lester Mackey and
Danielle Belgrave and
Angela Fan and
Ulrich Paquet and
Jakub M. Tomczak and
Cheng Zhang},
 title = {Improved Distribution Matching Distillation for Fast Image Synthesis},
 url = {http://papers.nips.cc/paper\_files/paper/2024/hash/54dcf25318f9de5a7a01f0a4125c541e-Abstract-Conference.html},
 year = {2024}
}

@inproceedings{goodfellow2014generative,
 author = {Ian J. Goodfellow and
Jean Pouget{-}Abadie and
Mehdi Mirza and
Bing Xu and
David Warde{-}Farley and
Sherjil Ozair and
Aaron C. Courville and
Yoshua Bengio},
 bibsource = {dblp computer science bibliography, https://dblp.org},
 booktitle = {Advances in Neural Information Processing Systems 27: Annual Conference
on Neural Information Processing Systems 2014, December 8-13 2014,
Montreal, Quebec, Canada},
 editor = {Zoubin Ghahramani and
Max Welling and
Corinna Cortes and
Neil D. Lawrence and
Kilian Q. Weinberger},
 pages = {2672--2680},
 title = {Generative Adversarial Nets},
 url = {https://proceedings.neurips.cc/paper/2014/hash/5ca3e9b122f61f8f06494c97b1afccf3-Abstract.html},
 year = {2014}
}

@inproceedings{lipman2022flow,
 author = {Yaron Lipman and
Ricky T. Q. Chen and
Heli Ben{-}Hamu and
Maximilian Nickel and
Matthew Le},
 bibsource = {dblp computer science bibliography, https://dblp.org},
 booktitle = {The Eleventh International Conference on Learning Representations,
{ICLR} 2023, Kigali, Rwanda, May 1-5, 2023},
 publisher = {OpenReview.net},
 title = {Flow Matching for Generative Modeling},
 url = {https://openreview.net/pdf?id=PqvMRDCJT9t},
 year = {2023}
}

@inproceedings{schuhmann2022laion,
 author = {Christoph Schuhmann and
Romain Beaumont and
Richard Vencu and
Cade Gordon and
Ross Wightman and
Mehdi Cherti and
Theo Coombes and
Aarush Katta and
Clayton Mullis and
Mitchell Wortsman and
Patrick Schramowski and
Srivatsa Kundurthy and
Katherine Crowson and
Ludwig Schmidt and
Robert Kaczmarczyk and
Jenia Jitsev},
 bibsource = {dblp computer science bibliography, https://dblp.org},
 booktitle = {Advances in Neural Information Processing Systems 35: Annual Conference
on Neural Information Processing Systems 2022, NeurIPS 2022, New Orleans,
LA, USA, November 28 - December 9, 2022},
 editor = {Sanmi Koyejo and
S. Mohamed and
A. Agarwal and
Danielle Belgrave and
K. Cho and
A. Oh},
 title = {{LAION-5B:} An open large-scale dataset for training next generation
image-text models},
 url = {http://papers.nips.cc/paper\_files/paper/2022/hash/a1859debfb3b59d094f3504d5ebb6c25-Abstract-Datasets\_and\_Benchmarks.html},
 year = {2022}
}

@inproceedings{xiao2024florence,
 author = {Bin Xiao and
Haiping Wu and
Weijian Xu and
Xiyang Dai and
Houdong Hu and
Yumao Lu and
Michael Zeng and
Ce Liu and
Lu Yuan},
 bibsource = {dblp computer science bibliography, https://dblp.org},
 booktitle = {{IEEE/CVF} Conference on Computer Vision and Pattern Recognition,
{CVPR} 2024, Seattle, WA, USA, June 16-22, 2024},
 doi = {10.1109/CVPR52733.2024.00461},
 pages = {4818--4829},
 publisher = {{IEEE}},
 title = {Florence-2: Advancing a Unified Representation for a Variety of Vision
Tasks},
 url = {https://doi.org/10.1109/CVPR52733.2024.00461},
 year = {2024}
}

@misc{ravi2024sam,
 author = {Ravi, Nikhila and Gabeur, Valentin and Hu, Yuan-Ting and Hu, Ronghang and Ryali, Chaitanya and Ma, Tengyu and Khedr, Haitham and R{\"a}dle, Roman and Rolland, Chloe and Gustafson, Laura and others},
 title = {{SAM} 2: Segment Anything in Images and Videos},
 year = {2024},
 eprint = {2408.00714},
 archivePrefix = {arXiv}
}

@misc{carion2025sam,
 author = {Carion, Nicolas and Gustafson, Laura and Hu, Yuan-Ting and Debnath, Shoubhik and Hu, Ronghang and Suris, Didac and Ryali, Chaitanya and Alwala, Kalyan Vasudev and Khedr, Haitham and Huang, Andrew and others},
 title = {{SAM} 3: Segment Anything with Concepts},
 year = {2025},
 eprint = {2511.16719},
 archivePrefix = {arXiv}
}

@inproceedings{heusel2017gans,
 author = {Martin Heusel and
Hubert Ramsauer and
Thomas Unterthiner and
Bernhard Nessler and
Sepp Hochreiter},
 bibsource = {dblp computer science bibliography, https://dblp.org},
 booktitle = {Advances in Neural Information Processing Systems 30: Annual Conference
on Neural Information Processing Systems 2017, December 4-9, 2017,
Long Beach, CA, {USA}},
 editor = {Isabelle Guyon and
Ulrike von Luxburg and
Samy Bengio and
Hanna M. Wallach and
Rob Fergus and
S. V. N. Vishwanathan and
Roman Garnett},
 pages = {6626--6637},
 title = {GANs Trained by a Two Time-Scale Update Rule Converge to a Local Nash
Equilibrium},
 url = {https://proceedings.neurips.cc/paper/2017/hash/8a1d694707eb0fefe65871369074926d-Abstract.html},
 year = {2017}
}

@inproceedings{radford2021learning,
 author = {Alec Radford and
Jong Wook Kim and
Chris Hallacy and
Aditya Ramesh and
Gabriel Goh and
Sandhini Agarwal and
Girish Sastry and
Amanda Askell and
Pamela Mishkin and
Jack Clark and
Gretchen Krueger and
Ilya Sutskever},
 bibsource = {dblp computer science bibliography, https://dblp.org},
 booktitle = {Proceedings of the 38th International Conference on Machine Learning,
{ICML} 2021, 18-24 July 2021, Virtual Event},
 editor = {Marina Meila and
Tong Zhang},
 pages = {8748--8763},
 publisher = {{PMLR}},
 series = {Proceedings of Machine Learning Research},
 title = {Learning Transferable Visual Models From Natural Language Supervision},
 url = {http://proceedings.mlr.press/v139/radford21a.html},
 volume = {139},
 year = {2021}
}

@inproceedings{zhang2018unreasonable,
 author = {Richard Zhang and
Phillip Isola and
Alexei A. Efros and
Eli Shechtman and
Oliver Wang},
 bibsource = {dblp computer science bibliography, https://dblp.org},
 booktitle = {2018 {IEEE} Conference on Computer Vision and Pattern Recognition,
{CVPR} 2018, Salt Lake City, UT, USA, June 18-22, 2018},
 doi = {10.1109/CVPR.2018.00068},
 pages = {586--595},
 publisher = {{IEEE} Computer Society},
 title = {The Unreasonable Effectiveness of Deep Features as a Perceptual Metric},
 url = {http://openaccess.thecvf.com/content\_cvpr\_2018/html/Zhang\_The\_Unreasonable\_Effectiveness\_CVPR\_2018\_paper.html},
 year = {2018}
}

@inproceedings{gatys2016image,
 author = {Leon A. Gatys and
Alexander S. Ecker and
Matthias Bethge},
 bibsource = {dblp computer science bibliography, https://dblp.org},
 booktitle = {2016 {IEEE} Conference on Computer Vision and Pattern Recognition,
{CVPR} 2016, Las Vegas, NV, USA, June 27-30, 2016},
 doi = {10.1109/CVPR.2016.265},
 pages = {2414--2423},
 publisher = {{IEEE} Computer Society},
 title = {Image Style Transfer Using Convolutional Neural Networks},
 url = {https://doi.org/10.1109/CVPR.2016.265},
 year = {2016}
}

@article{wang2004image,
 author = {Wang, Zhou and Bovik, Alan C and Sheikh, Hamid R and Simoncelli, Eero P},
 journal = {IEEE transactions on image processing},
 number = {4},
 pages = {600--612},
 publisher = {IEEE},
 title = {Image quality assessment: from error visibility to structural similarity},
 volume = {13},
 year = {2004}
}

@inproceedings{hu2025turbo3d,
 author = {Hu, H. and Yin, T. and Luan, F. and Hu, Y. and Tan, H. and Xu, Z. and Bi, S. and Tulsiani, S. and Zhang, K.},
 booktitle = {Proceedings of the IEEE/CVF Conference on Computer Vision and Pattern Recognition},
 pages = {23668--23678},
 title = {{Turbo3D}: Ultra-Fast Text-to-3D Generation},
 year = {2025}
}

@misc{hurst2024gpt,
 author = {Hurst, Aaron and Lerer, Adam and Goucher, Adam P and Perelman, Adam and Ramesh, Aditya and Clark, Aidan and Ostrow, AJ and Welihinda, Akila and Hayes, Alan and Radford, Alec and others},
 title = {{GPT-4o} System Card},
 year = {2024},
 eprint = {2410.21276},
 archivePrefix = {arXiv}
}
}


\clearpage

\appendix

\section{Zero-Shot Generalization}

\begin{figure}[!h]
    \centering
    \includegraphics[width=0.48\textwidth]{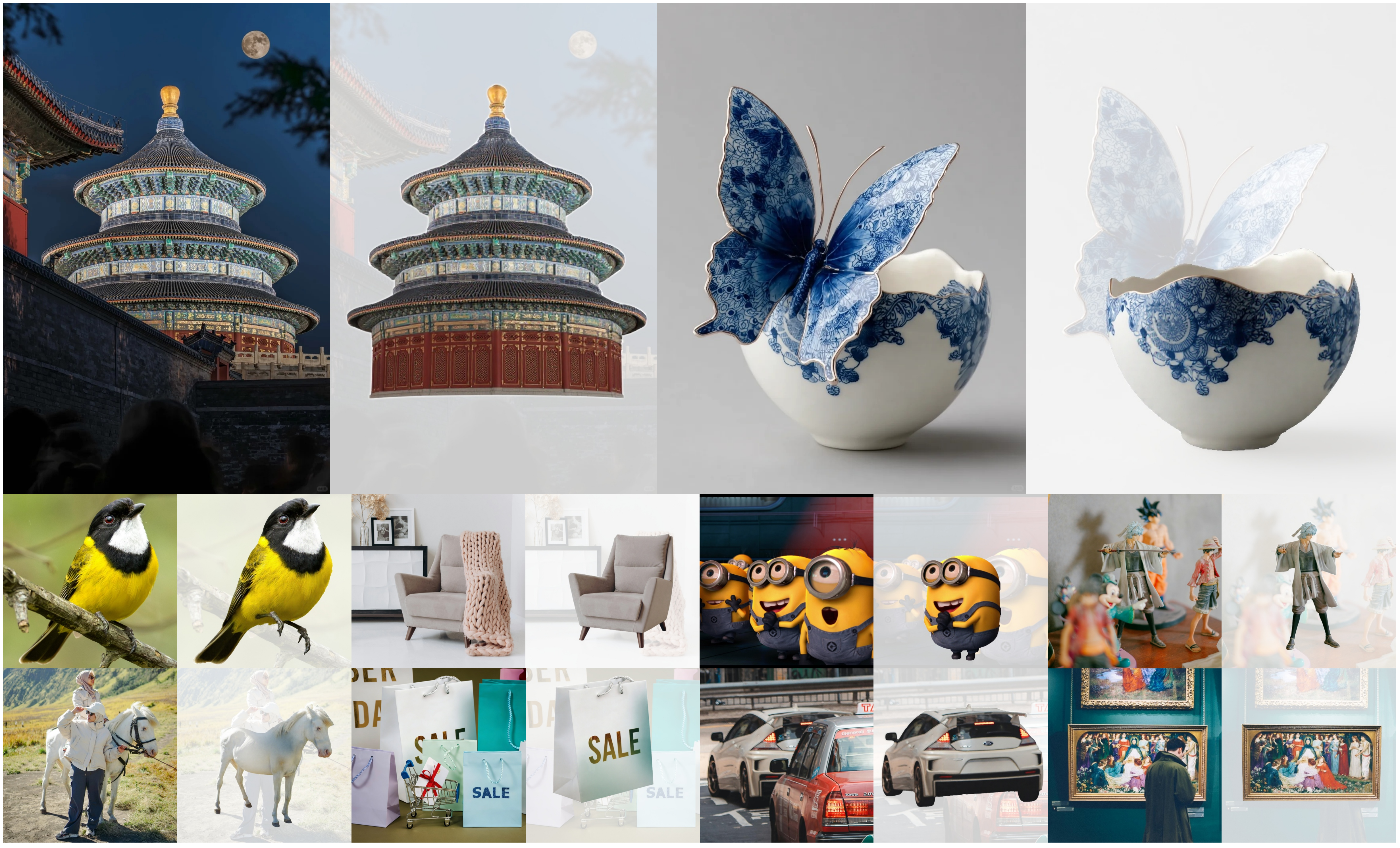}
    \caption{Generalization and High-Quality Amodal Completion on Open-World Images.}
  \label{fig:example}
\end{figure}

We evaluate the zero-shot generalization ability of our model on out-of-domain images. As shown in Fig.~\ref{fig:example}, our method produces structurally coherent and visually plausible completions across diverse scenes, object categories, and occlusion patterns, despite having no exposure to these specific domains during training. These results demonstrate that the strong generative priors inherited from the FLUX.1-Fill backbone, combined with our dual-teacher distillation framework, enable robust generalization beyond the training distribution.

\section{Implementation Details}

\textbf{Structure Teacher.} The Structure Teacher is built on FLUX.1-Fill by adding the full input image as an additional conditioning signal in the transformer's embedder and inserting LoRA layers of rank 64. We fine-tune it on SynergyAmodal16K, which provides 16K paired visible and amodal instances, with all images resized to $1024 \times 1024$. We use the AdamW optimizer with a learning rate of $4 \times 10^{-4}$ and an effective batch size of 32 for 10K iterations, corresponding to roughly 20 epochs over the dataset. Following SynergyAmodal, a lightweight alpha decoder is trained on the teacher's latent features to predict the complete instance mask; this decoder is reused by the student. The Detail Teacher is the original FLUX.1-Fill model, and both teachers remain frozen during distillation.

\textbf{Dual-Teacher Distillation.} The unlabeled data pool consists of 537K LAION images with a shorter side of at least 1024 pixels. Florence-2 generates dense captions and SAM2 extracts instance masks, yielding 1.78M training instances. The student is trained at $1024 \times 1024$ resolution with AdamW, a learning rate of $3 \times 10^{-5}$, a batch size of 2, and 30K iterations, with samples randomly drawn at each step. Following DMD, the student and the fake score model are updated in an alternating 1:5 ratio. Noise-Adaptive Teacher Routing uses the threshold $\sigma=0.759$, i.e., timestep 500 of the 1000-step schedule before shifting: the Structure Teacher supervises the high-noise timesteps and the Detail Teacher supervises the low-noise timesteps. Distribution matching is performed in the RGB latent space while the alpha channel is excluded, and the student reuses the alpha decoder of the Structure Teacher. The visible-region loss weight is $\lambda=0.1$.

\section{Additional Ablation Study}

In the main paper, we report ablation results on COCOA and BSDSA. Here we provide complementary results on the Ao et al. benchmark in Tab.~\ref{tab.ablation_supp}, covering the VG, COCO-A, and Free Images subsets. All metrics compare the completed instance with the original visible observation, and thus measure consistency rather than hidden-region plausibility.

The three variants exhibit a consistent pattern across subsets. Distilling the Structure Teacher alone (ST-Distill) improves FID, LPIPS, Feature Similarity, and SSIM over ST, confirming that distillation transfers much of the teacher's structural knowledge into a 4-step student. However, ST-Distill does not improve every metric: its CLIP score on VG drops slightly from 29.118 to 28.763, and its mIoU gains in the main table remain moderate. Adding the Detail Teacher without routing (ST+DT) further lowers FID but degrades structure, as shown in the main ablation. DTD-Amodal, which combines both teachers through NATR, achieves the best LPIPS, Feature Similarity, and SSIM on all three subsets, as well as the best CLIP on COCO-A and Free Images; ST remains slightly higher on VG CLIP. These results mirror the trends on COCOA and BSDSA, confirming that noise-level routing preserves structural accuracy while improving visual detail.

\begin{table}[h] 
    \centering
    \resizebox{1\columnwidth}{!}{%
        \begin{tabular}{@{}llcccc@{}} 
        \toprule
            % --- Header Rows ---
            \multirow{3}{*}{Dataset} & \multirow{3}{*}{Method} & Class & Visual & Semantic & Structural \\
            & & Relevance & Consistency & Consistency & Consistency \\
        \cmidrule(lr){3-3} \cmidrule(lr){4-4} \cmidrule(lr){5-5} \cmidrule(lr){6-6}
            & & CLIP $\uparrow$ & LPIPS $\downarrow$ & Feature Sim. $\uparrow$ & SSIM $\uparrow$ \\
        \midrule
            \multirow{3}{*}{VG} 
            & ST & \bf 29.118 & 0.258 & 0.724 & 0.781 \\
             & ST-Distill & 28.763 & 0.207 & 0.761 & 0.815 \\
            & \textbf{DTD-Amodal} & 28.789 & \bf 0.191 & \bf 0.765 & \bf 0.832 \\ 
        \midrule
            \multirow{3}{*}{COCO-A}
            & ST & 27.825 & 0.312 & 0.658 & 0.741 \\ 
            & ST-Distill & 27.924 & 0.244 & 0.720 & 0.809 \\
            & \textbf{DTD-Amodal} & \bf 27.976 & \bf 0.233 & \bf 0.725 & \bf 0.812 \\ 
        \midrule
            \multirow{3}{*}{Free Images} 
            & ST & 28.736 & 0.256 & 0.703 & 0.762 \\
            & ST-Distill & 29.031 & 0.203 & 0.772 & 0.839 \\
            & \textbf{DTD-Amodal} & \bf 29.191 & \bf 0.183 & \bf 0.787 & \bf 0.857 \\ 
        \bottomrule
        \end{tabular}
    }
    \vspace{4pt}
    \caption{Additional ablation study on the Ao et al. benchmark. ST: pre-trained Structure Teacher. ST-Distill: student distilled from the Structure Teacher only. DTD-Amodal: student distilled from both teachers with NATR.}
    \label{tab.ablation_supp}
\end{table}

\section{More Qualitative Comparison}

\begin{figure*}[!t]
    \centering
    \includegraphics[width=1\textwidth]{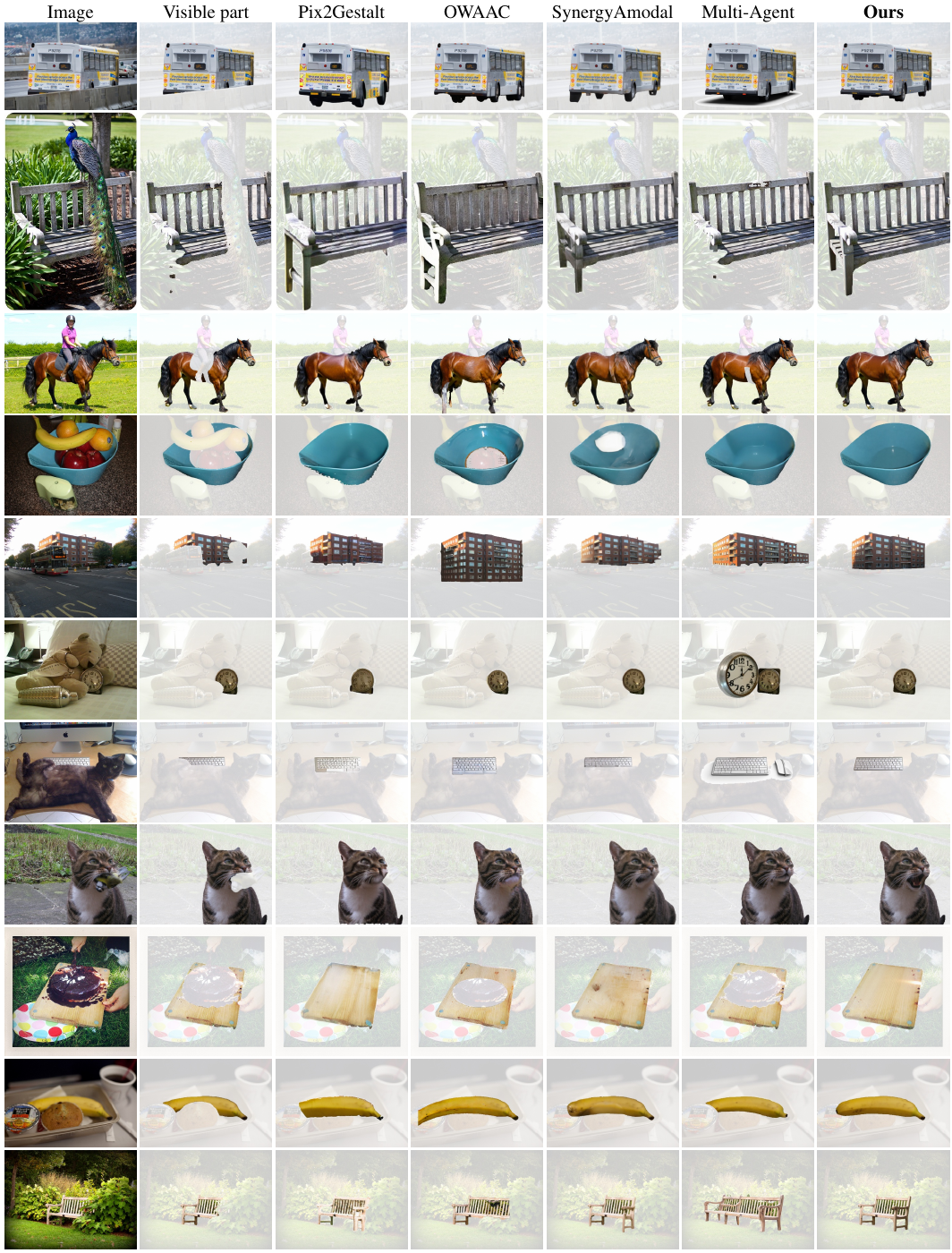}
    \caption{Additional qualitative comparison (part 1 of 2).}
  \label{fig:qualitative1}
\end{figure*}

\begin{figure*}[!t]
    \centering
    \includegraphics[width=1\textwidth]{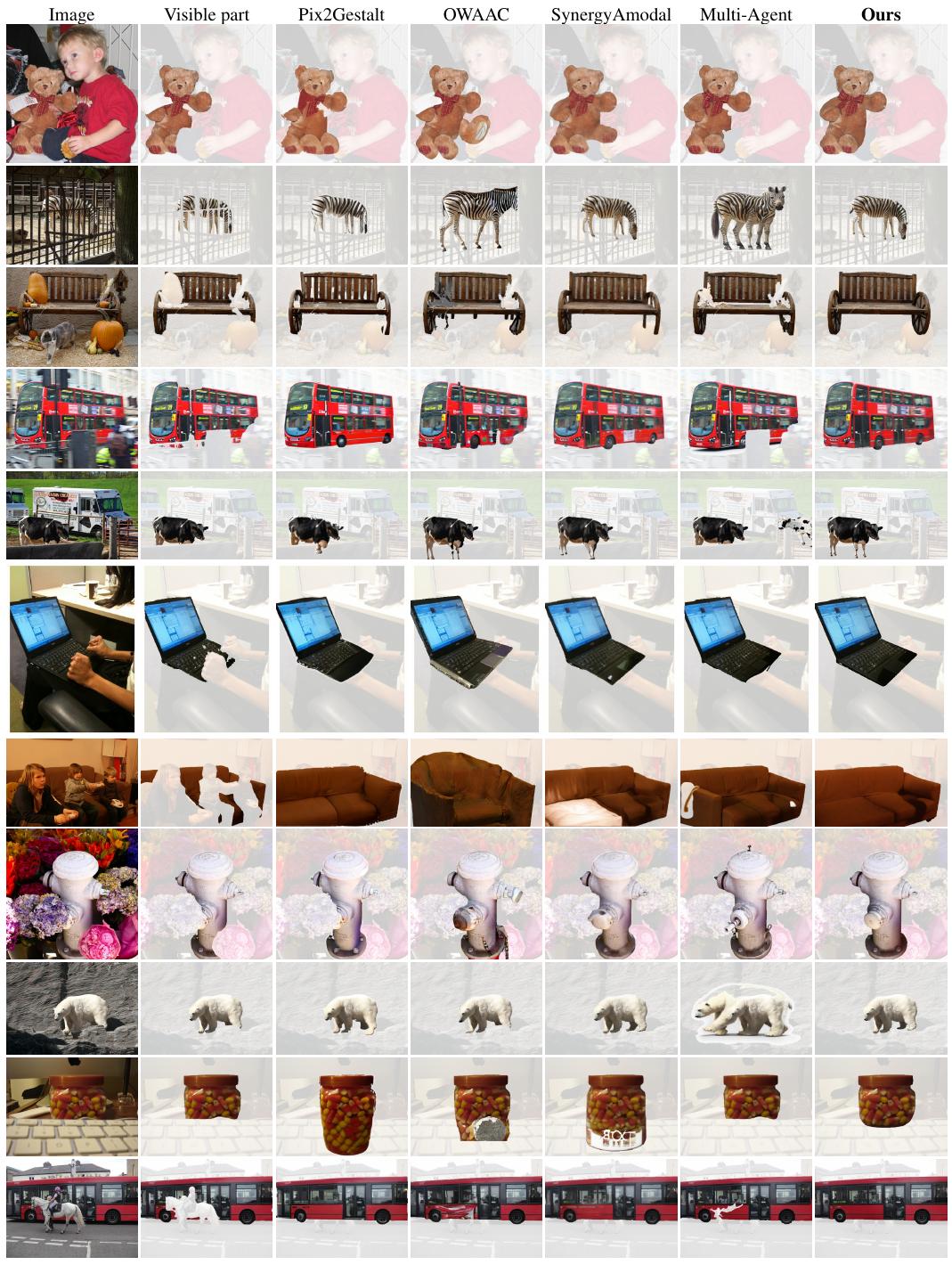}
    \caption{Additional qualitative comparison (part 2 of 2).}
  \label{fig:qualitative2}
\end{figure*}

Figs.~\ref{fig:qualitative1} and \ref{fig:qualitative2} provide additional qualitative comparisons covering diverse object categories, indoor and outdoor scenes, and complex occlusion patterns.

Existing methods exhibit several common failure modes. OWAAC often fails to recover correct object structures due to iterative error accumulation, while Multi-Agent frequently fills semantically incorrect content due to inaccurate occlusion reasoning. Pix2Gestalt produces visible distortions at low resolution, and SynergyAmodal struggles to preserve fine-grained details such as text or facial features. In contrast, our dual-teacher framework integrates structural reasoning with detail synthesis, producing consistent geometry and photorealistic textures.

\clearpage

\end{document}